\pdfoutput=1
\documentclass[acmsmall,nonacm,acmthm=false]{acmart}
\usepackage{enumitem}

\newtheorem{theorem}{Theorem}
\newtheorem{definition}[theorem]{Definition}

\newtheorem{example}[theorem]{Example}

\newtheorem{lemma}[theorem]{Lemma}

\newcommand{\h}{\mbox{-}}

\DeclareMathOperator\var{Var}

\newcommand{\problemFont}[1]{\textsc{#1}}

\newcommand{\MABD}{\protect\ensuremath\problemFont{ABD}}
\newcommand{\pABD}{\protect\ensuremath\problemFont{degABD}}

\newcommand{\CNF}{\protect\ensuremath\text{CNF}}

\newcommand{\degABD}[1]{\protect\ensuremath{\problemFont{deg-#1-ABD}}}

\newcommand{\SAT}{\protect\ensuremath\problemFont{SAT}}

\newcommand{\KB}{\protect\ensuremath\text{KB}}

\newcommand{\NP}{\protect\ensuremath\text{NP}}

\newcommand{\Lits}[1]{\protect\ensuremath{{\mathrm{Lits}(#1)}}}

\newcommand{\bowtievar}[1]{\underset{#1}{\bowtie}}

\title{Beating Exhaustive Search for Degree-Bounded Abductive Reasoning}

\author{Victor Lagerkvist}
\email{victor.lagerkvist@liu.se}
\affiliation{
  \department{Department of Computer and Information Science}
  \institution{Link\"oping University}
  \country{Sweden}}

\author{Mohamed Maizia}
\email{mohamed.maizia@ju.se}
\affiliation{
  \department{Department of Computer and Information Science}
  \institution{Link\"oping University}
  \country{Sweden}}
\affiliation{
  \department{Department of Computer Science and Informatics}
  \institution{J\"onk\"oping University}
  \country{Sweden}}

\author{Johannes Schmidt}
\email{johannes.schmidt@ju.se}
\affiliation{
  \department{Department of Computer Science and Informatics}
  \institution{J\"onk\"oping University}
  \country{Sweden}}

\begin{document}

\begin{abstract}
Explainable AI has become a pressing issue since 
modern AI systems operate as opaque boxes and may produce answers where it is difficult to justify how the answer was obtained.
Generating (consistent) explanations is a non-monotone reasoning task known as \emph{abduction} and we ideally want to perform it as efficiently as possible.
But abduction is hard: it is $\Sigma^P_2$-complete in general, and under standard assumptions cannot be solved much faster than exhaustive $2^n$ search ($n$ is the number of variables in the knowledge base). A recent result of Lagerkvist, Maizia, and Schmidt (IJCAI~2025) broke this barrier for a handful of specific constraint languages. We present a complementary approach that applies to any knowledge base in conjunctive normal form. Rather than restricting the clauses, we restrict structure: we bound the maximum number of times a variable may occur (the \emph{degree}). We first give a sharp characterization of how a constant degree bound affects the classical complexity and determine the threshold values where the problem jumps from tractable to NP-complete, or  to $\Sigma^P_2$-complete. Our main algorithmic result is then an algorithm that, for every constant degree bound, solves abduction in $c^n$ time for some $c < 2$. We improve this for certain specific knowledge bases and e.g.\ show that if the maximum degree is 2 the resulting abduction problem can be solved in $1.3247^n$ time.
\end{abstract}

\maketitle

\section{Introduction}

Imagine a large language model that, partway through a conversation, returns a
particular answer. We are naturally skeptic and want to know \emph{why} that
particular answer was obtained. If we view the answer as an observation to be
explained (a \emph{manifestation}), the chat history and chain-of-thought logs
as a logical theory (a \emph{knowledge base}), and the admissible assumptions we
are allowed to use in the explanation (a \emph{hypothesis}), this is an instance
of an \emph{abduction} problem, modeled as a triple $(\KB, H, M)$. We want to
find an \emph{explanation}, i.e., a set $E$ of literals over $H$ that is
consistent with the knowledge base ($\KB \wedge E$ is satisfiable) and accounts
for every manifestation ($\KB \wedge E \models M$). Since LLMs often struggle to
justify their reasoning~\cite{TurpinMPB23} it may be desirable to couple an LLM
with a formal, abductive component, either used directly as a solver whenever
the user requests an explanation, or used during training as a verifier that
checks candidate explanations and retains only the valid ones as
(guaranteed-correct) training examples. This has been used successfully for
\emph{monotone} reasoning, where it has allowed LLMs to solve Olympiad-level
mathematical problems and has greatly improved mathematical reasoning
capabilities~\cite{AlphaProof2025,VerifyRefineIMO2025,QuanVDF24,PanAWW23}. Since
this setup needs to solve a huge number of abduction instances, any improvement
over exhaustive search is highly desirable. However, abduction is
$\Sigma^P_2$-complete in general~\cite{EiterG95} and we thus expect it to be
\emph{much} harder than NP-complete problems such as the propositional
satisfiability (SAT) problem. Exhaustive search solves abduction in $2^n$ time
(where $n$ is the number of variables in the knowledge base) by checking
satisfiability and entailment for each subset of $H$, but in contrast to SAT
this upper bound is hard to improve: abduction restricted to $k$-clauses
is not believed to be solvable substantially faster than $2^n$ for \emph{any} $k \geq 4$~\cite{lagerkvist2025b}.
Lagerkvist et al.~\citeyear{lagerkvist2025b} simultaneously showed that
improvements for specific languages, e.g., \emph{exact satisfiability} and
\emph{linear equations}, were possible, but these algorithms seem too narrow to
provide a meaningful, general speed-up.

In this paper we rather than chasing improvements for very specific constraint languages pursue a \emph{structural} restriction where we bound the number of times a variable is allowed to appear in the knowledge base (the \emph{degree}). 
This is one of the most fundamental and well-studied parameters for SAT, CSP, QBF, and related problems~\cite{tovey,KratochvilST93,Dubois90,BermanKS03,DalmauF03,bounded_degree_qbf,jonsson2017,lagerkvist2020f} but has previously not been considered for abduction. We then make two major contributions. First, in Section~\ref{sec:para} we analyze the \emph{parameterized} complexity of abduction parameterized by the maximum degree $k$. Here, the goal is typically to establish \emph{fixed parameter tractability} (FPT), i.e., an algorithm running in $f(k) \cdot ||I||^{O(1)}$ time for some computable function $f \colon \mathbb{N} \to \mathbb{N}$ ($||I||$ is the size of the instance $I$). However, we quickly observe that we for almost all cases obtain \emph{para-hardness}, i.e., if the given problem is complete for some class (NP or $\Sigma^P_2$ in the case of abduction) then there exists a fixed constant $D$ such that the $D$-degree-bounded abduction problem is complete for that class, too. This makes it tempting to determine the exact cut-off of $D$, i.e., when the problems jumps from P, to NP-complete, or to $\Sigma^P_2$-complete. We succeed with this for all commonly studied fragments of abduction and find that the relevant jumps in complexity happen at very small values of $D$ (2 or 3). For example, abduction with knowledge base given in unrestricted CNF is NP-complete for $D = 2$ but $\Sigma^P_2$-complete already at $D = 3$. 

In Section~\ref{sec:faster} we take a more ``fine-grained'' approach and want to find algorithms with a running time dominated by $c^n$ for
$c < 2$, where $c$ is allowed to depend on the degree bound $D$. However, the
knowledge base is unrestricted, i.e., may contain clauses of arbitrary length.
Our algorithm exploits the degree bound from
two opposite directions. First, we use a brute-force search that
enumerates all assignments to the hypothesis set $H$ and completes each with a
SAT solver tuned to degree-bounded formulas on the remaining $n - |H|$
variables. This is efficient when $H$ is sufficiently small. The second inverts the
problem: instead of guessing explanations it \emph{generates} them as
consequences of $\KB \wedge \neg M$. 
This approach of generating explanation candidates is known as \emph{consequence finding} via resolution \cite{Inoue92, Inoue2002, Marquis95, Marquis2000, Val99, Val00}.
In general, this does not give a speed-up (recall that propositional abduction is not solvable faster than $2^n$ time under the SETH) but we show that the degree bound controls the resolution explosion: a connected derivation over the
$m = n - |H|$ eliminated variables can involve at most $(D-1)m + 1$ clauses, so
the entire candidate set has size (ignoring polynomial factors) $2^{(D-1)(n-|H|)}$. This is small precisely when
$H$ is large. It is worth remarking that this algorithm never explicitly computes the resolution
closure, and runs in polynomial space. It pays for this with only a linear overhead for
entailment checks. We then run the two algorithms in parallel and stop at the first answer.
Informally, we obtain the following (made precise in Theorem~\ref{thm:hybridAlg}).

\begin{theorem}(Informal) \label{thm:informal}
For every $D \geq 0$ the $D$-degree-bounded  abduction problem over CNF knowledge bases
is solvable in time $c_D^n$ for some constant $c_D < 2$.
\end{theorem}

As we prove in Section~\ref{sec:para} the $D$-degree-bounded abduction problem is $\Sigma^P_2$-complete whenever  $D \geq 3$, so Theorem~\ref{thm:informal} does actually give substantial improvements to a genuinely hard abduction problem.
Additionally, we obtain sharper results for certain  fragments and concrete values of $D$, e.g., for $D = 2$ the problem is only NP-complete and we manage to solve it in $1.3247^n$ time. All of these bounds are likely improvable, and it is an interesting open question how far these bounds can be pushed. We discuss potential improvements and other open questions in Section~\ref{sec:conclusion}.

\section{Preliminaries} \label{sec:preliminaries}

We begin by introducing the most important notions.

\subsection{Clauses and Constraint Languages}

A \emph{constraint language} is a set of relations $\Gamma$ over the Boolean domain $\{0,1\}$. A \emph{$\Gamma$-formula} over variables $V$ is a conjunctive formula $\bigwedge_{1 \leq i \leq m} R_i(\mathbf{x}_i)$ where $R_i \in \Gamma$ is a $k_i$-ary relation and $\mathbf{x}_i \in V^{k_i}$ a $k_i$-tuple of variables. If $\phi$ is a $\Gamma$-formula over variables $V$ we often write $\var(\phi) = V$, and typically view $\phi$ as a set, rather than as a conjunction. An assignment $f \colon \var(\phi) \to \{0,1\}$ \emph{satisfies} $\phi$ if $f(\mathbf{x}_i) \in R_i$ for each constraint $R_i(\mathbf{x}_i) \in \phi$ (the function $f$ is applied to each component of the variable tuple $\mathbf{x}_i$).
For a constraint language $\Gamma$ we write $\SAT(\Gamma)$ for the \emph{satisfiability} problem over $\Gamma$, i.e., given a $\Gamma$-formula $\KB$, decide if there exists a function $f \colon \var(\KB) \to \{0,1\}$ that satisfies the instance (a \emph{model}).
Depending on the constraint language $\Gamma$ we can model different types of problems, and we now define some  important constraint languages and sets of clauses.

\begin{enumerate}

    \item \textbf{CNF and $k$-CNF.}
    A \emph{conjunctive normal form} (CNF) formula is a conjunction of
    clauses, where each clause is a disjunction of literals (a variable or
    its negation). A $k$-CNF formula is a CNF formula in which every clause
    has arity at most~$k$.

    \item \textbf{CNF$^+$ and CNF$^{-}$}
    A \emph{positive} (or \emph{monotone}) CNF formula is a CNF formula in
    which every literal is positive. Negative CNF formulas are defined dually. We let CNF$^+$ be the set of all positive CNF clauses, and CNF$^-$ all negative CNF clauses.

    \item \textbf{Horn.}
    A \emph{Horn} formula is a CNF formula in which every clause contains
    at most one positive literal.

   \item \textbf{NAE and $k$-NAE.}
    A \emph{sign-pattern} is a tuple $s = (s_1, \ldots, s_k) \in \{0,1\}^k$.
    Given a sign-pattern $s$, let $0_s$ denote the unique tuple
    $(a_1,\ldots,a_k) \in \{0,1\}^k$ such that
    $\sum_{i=1}^k (s_i \oplus a_i) = 0$,
    and let $1_s$ denote the unique tuple such that
    $\sum_{i=1}^k (s_i \oplus a_i) = k$.
    The \emph{Not-All-Equal} relation induced by $s$ is then
        $R^s_{\mathrm{NAE}} \;=\; \{0,1\}^k \setminus \{0_s,\, 1_s\}$,
    i.e., it accepts all assignments except those where all literals take
    the same value.  We write $k$-NAE for the set of all such
    relations of arity at most $k$, and NAE for the union over all arities. Since it is cumbersome to specify the sign-pattern for constraints we e.g. simply write NAE$(x_1, x_2, \neg x_3)$ rather than $R^{(1,1,0)}(x_1, x_2, x_3)$.

 \item \textbf{NAE$^+$.}
    \emph{Monotone NAE} (NAE$^+$) is the restriction of NAE to positive
    literals only.  

\end{enumerate}

We combine these notions in the obvious way. E.g., 2-CNF$^+$ is the language containing the positive clauses $(x)$ and $(x_1 \lor x_2)$.
We do not make a sharp distinction between a clause (e.g. $(x_1 \lor x_2 \lor \neg x_3)$ and its defining relation ($\{0,1\}^3 \setminus \{(0,0,1)\}$ in this case). To ease the notation we for $k \geq 1$ write $k$-SAT rather than $\SAT(k\h\mathrm{CNF})$.

\subsection{The Propositional Abduction Problem}

Next, we define the propositional abduction problem. We remark that there are many different forms of abduction in the literature and that our problem sometimes goes under the name \emph{symmetric abduction}. For a set of variables $V$ we let $\Lits{V} = V \cup \{\neg x \mid x \in V\}$ be the set of literals over $V$.

\begin{definition}
For a constraint language $\Gamma$ we define the propositional abduction problem over $\Gamma$ ($\MABD(\Gamma)$).
\begin{itemize}
\item An instance is given by $(\KB, H, M)$, where $\KB$ is a $\Gamma$-formula, and $H$ and $M$ sets of variables, referred to as {\em hypothesis} and {\em manifestation}.
\item We let $V = \var(\KB) \cup H \cup M$ be the set of variables and write $n = |V|$ for its cardinality. 
\item The question is whether there exists a set $E \subseteq \Lits{H}$ such that 1) $\KB \wedge E$ is satisfiable, and 2) $\KB \wedge E \models M$. If such an $E$ exists, it is called an $\emph{explanation}$ for $M$. If $\var(E) = H$, it is called a \emph{full} explanation.
\end{itemize}
\end{definition}

For finite constraint languages $\Gamma$ we do not care about the representation. However, when $\Gamma$ is infinite, e.g., the set of all CNF clauses, or the set of all Horn clauses, we always represent $\KB$ in clausal form. We have the following intractable cases due to several different authors~\cite{SelmanL90, EiterG95, CreignouZ06, NordhZ08} (a full dichotomy is known but we refrain from formulating it since we in this paper concentrate on intractability).

\begin{theorem}[Partial complexity classification of $\MABD(\Gamma)$]
\label{thm:dichotomy}
    $\MABD(k\h\mathrm{CNF})$ and $\MABD(k\h\mathrm{NAE}^+)$ are
        $\Sigma^P_2$-complete for each $k \geq 3$, 
and
         $\MABD(\mathrm{Horn})$, $\MABD(\mathrm{Dual\text{-}Horn})$, 
        $\MABD(k\h\mathrm{CNF}^+)$ for $k \geq 2$, are $\mathrm{NP}$-complete.
\end{theorem}

\subsection{Parameterized Complexity and Variable Degree}

    A \emph{parameterized} problem is a subset of $\Sigma^* \times \mathbb{N}$ (for some alphabet $\Sigma$). It is said to be \emph{fixed parameter tractable} (FPT) if each instance $(I,k)$ can be decided in 
    $f(k) \cdot ||I||^{O(1)}$ time, where $||I||$ is the number of bits required to represent $I$. 

In this paper we will primarily be interested in using the \emph{degree} of a variable as a parameter. 

\begin{definition}
Let $\KB$ be a $\Gamma$-formula and let $x \in \var(\KB)$.
\begin{enumerate}
    \item 
    The \emph{degree} of $x$ in $c = R_i(x^i_1, \ldots, x^i_{k_i}) \in \KB$ is defined as $\mathrm{Deg}(c,x) = |\{j \mid 1 \leq j \leq k_i, x = x^i_{j}\}|$,
    \item 
    The \emph{degree} of $x$ in $\KB$ is defined as $\mathrm{Deg}(\KB, x) = \Sigma_{c \in KB} \mathrm{Deg}(c, x)$. 
    \end{enumerate}
\end{definition}

    Thus, the degree is simply the total number of appearances of a variable in $\KB$ (where multiple appearances in the same constraint contributes towards the degree).

\begin{definition}
    $\pABD(\Gamma)$ is the $\MABD(\Gamma)$  problem  where each instance $(\KB, H, M)$ has parameter $\max \{\mathrm{Deg}(\KB, x) \mid x \in \var(\KB)\}$.
\end{definition}

For $D \in \mathbb{N}$ we define the $D$th \emph{slice} ($\degABD{D}(\Gamma)$) of $\pABD(\Gamma)$ to be $\pABD(\Gamma)$ restricted to instances with maximum degree $D$, i.e., the degree is fixed by $D$.

\begin{example}\label{ex:deg4}
Let $V = \{a,b,c,x,y\}$, $H=\{a,b,c\}$ , $M=\{x\}$. The knowledge base $\KB$ consists of the six clauses
\[
\small
\begin{array}{lll}
C_1\colon\ \neg a\vee x\vee y\qquad & C_2\colon\ \neg y\vee b\qquad & C_3\colon\ \neg c\vee x\\[2pt]
C_4\colon\ \neg x\vee a\vee c     & C_5\colon\ y\vee\neg b\vee c & C_6\colon\ \neg x\vee\neg y\vee\neg c.
\end{array}
\]
Each of $x,y,c$ occurs exactly four times and $a,b$ twice, so the instance has degree $D=4$.
Note that $\KB\not\models x$ so the empty set is not an explanation. The set $\{c\}$ is an explanation, since $\KB \land c$ is consistent and $\KB \land c \models x$. One verifies that $\{a, \neg b, \neg c\}$ is a full explanation.
\end{example}

\section{Complexity of Degree-bounded Abduction}
\label{sec:para}

In this section we consider the parameterized complexity of $\pABD(\Gamma)$ for the (intractable) constraint languages defined in Section~\ref{sec:preliminaries}. We begin by observing a straightforward hardness condition based on whether the language $\Gamma$ contains the equality relation $\mathsf{Eq} = \{(0,0), (1,1)\}$.

\begin{lemma}
    If $\mathsf{Eq} \in \Gamma$ and $\MABD(\Gamma)$ is $\mathrm{NP}$-hard,
    then $\degABD{3}(\Gamma)$ is $\mathrm{NP}$-hard.
\end{lemma}

\begin{proof} (Sketch)
   We take an instance $(\KB, H, M)$ of an $\mathrm{NP}$-hard
    abduction problem. We reduce it to $(\KB', H', M')$ where each variable has maximal degree 3 by for any variable $x_i \in \var(\KB)$ that appears in
    more than $3$ clauses $C_1, C_2, C_3, \ldots$, introducing new
    variables $x_{i1}, x_{i2}, x_{i3}, \ldots$  and constraining them as
    $\mathsf{Eq}(x_{i1}, x_{i2}),\, \mathsf{Eq}(x_{i2}, x_{i3}),\,\ldots$.
    Then we replace $x_i$ with $x_{ij}$ in each clause $C_j$. 
\end{proof}

This can be extended to languages that can \emph{express} equality by a suitable gadget construction. Thus, say that $\Gamma$ can express $\mathsf{Eq}$ if there exists a $\Gamma$-formula $\KB$ on $2 + k$ variables ($k \geq 0$) and distinct $x,y \in \var(\KB)$ such that $\sigma(x) = \sigma(y)$ in any satisfying assignment $\sigma \colon \var(\KB) \to \{0,1\}$. 
\begin{example}
If $\Gamma = \{R_{\neq}\}$ where $R_{\neq} = \{(0,1), (1,0)\}$ then $\KB = \{R_{\neq}(x_1, x_2), R_{\neq}(x_2, x_3)\}$ expresses $\mathsf{Eq}$, as witnessed by $x = x_1$, $y = x_3$. 
\end{example}
It is easy to verify that for any language $\Gamma$ where we can express equality we can find a constant $D \geq 0$ (depending on the degree of the variables required to implement $\mathsf{Eq}$) such that $\MABD(\Gamma)$ has a polynomial-time reduction to $\degABD{D}(\Gamma)$, and any lower bound for $\MABD(\Gamma)$ (NP-hard, or $\Sigma^2_P$-hard) transfers to $\degABD{D}(\Gamma)$. Moreover, it is known that almost all languages are able to express $\mathsf{Eq}$, with the sole two exceptions being languages contained in $\mathrm{CNF}^+ \cup \{(\neg x)\}$ and $\mathrm{CNF}^- \cup \{x\}$ (cf. Lemma~9 in Mahmood et al.~\citeyear{MahmoodMS21}). Thus, from a parameterized complexity sense the most interesting question is to find the exact cut-off value $D$ where $\degABD{D}(\Gamma)$ and $\degABD{(D+1)}(\Gamma)$ exhibit a jump in complexity. We manage to find these cut-off values for all cases in Theorem~\ref{thm:dichotomy}, which in particular rules out FPT for $\mathrm{CNF}^+ \cup \{(\neg x)\}$ and $\mathrm{CNF}^- \cup \{x\}$ (also, note that $\degABD{1}(\Gamma)$ is always trivially in P).

We begin by analyzing 2-CNF where we obtain a positive tractability result for degree 2, but NP-completeness for any higher degree (here, we state the result in terms of $2\mathrm{CNF}^+$ since it is a stronger result).

\begin{lemma} \label{lem:IS211deg2inP}
    $\degABD{2}(2\h\mathrm{CNF})$ is in P, but $\degABD{3}(2\h\mathrm{CNF}^+)$ is NP-complete.
\end{lemma}

\begin{proof}
For the first claim, 
    assume an arbitrary instance $(\KB, H, M)$ of     $\degABD{2}(2\mathrm{CNF})$.
    Let $X = V \setminus (M \cup H)$.
    We construct an equivalent instance whose knowledge base contains only
    variables in $M \cup H$ by eliminating each $x \in X$ as follows.
    If $x$ appears with only one polarity, delete all clauses containing
    $x$ (they are satisfied by setting $x$ to the appropriate value).
    If $x$ appears in two clauses with opposite polarities
    $(l_1 \lor x) \land (l_2 \lor \neg x)$,
    delete both clauses and add the resolvent $(l_1 \lor l_2)$.
    If all clauses containing some $m \in M$ are deleted during this
    process, then $m$ cannot be entailed and we return a ``no''-instance.
    The resulting formula $\KB$ contains only variables in $M \cup H$,
    remains in $2\h\mathrm{CNF}$, and has maximum degree 2. 
    For tractability we reduce to $2$-SAT. For any $m \in M$ appearing negatively in
    some clause, delete $\neg m$ from that clause, since any valid
    explanation forces $m$ to be true. For any $m \in M$ appearing positively
    in clauses $(h_1 \lor m) \land (h_2 \lor m)$, delete both clauses and
    add $(\neg h_1 \lor \neg h_2)$; if $m$ appears in only one clause
    $(h_1 \lor m)$, delete it and add the unit clause $(\neg h_1)$.
    The resulting formula is a $2$-SAT instance over $H$, which is
    solvable in polynomial time.

  For the second claim, membership in $\NP$ is trivial since $\MABD(2\h\mathrm{CNF}^+)$ is in NP. For hardness, we reduce from 3-SAT with maximum degree~3,
    where clauses may have arity at most~3. This problem is $\NP$-complete~\cite{tovey}. 
    Without loss of generality we assume each variable appears at least once
    positively and once negatively. Given a 3-SAT instance $F$, we construct
    an instance $(\KB, H, M)$ of $\degABD{3}(2\h\mathrm{CNF}^+)$ as follows.
    For each variable $x$ in $F$ we introduce two hypothesis variables
    $x_1, x_2 \in H$, representing the choice of setting $x$ to true or false
    respectively, and add the clause $(x_1 \lor x_2)$ to $\KB$. For each clause
    $c$ in $F$ we introduce a fresh manifestation variable $m_c \in M$ and add
    clauses to $\KB$ according to the arity of $c$:
    \begin{itemize}
        \item If $c = (l_1 \lor l_2 \lor l_3)$, add $(l_{1,i_1} \lor m_c)$,
              $(l_{2,i_2} \lor m_c)$, and $(l_{3,i_3} \lor m_c)$ to $\KB$.
        \item If $c = (l_1 \lor l_2)$, add $(l_{1,i_1} \lor m_c)$ and
              $(l_{2,i_2} \lor m_c)$ to $\KB$.
        \item If $c = (l_1)$, add $(l_{1,i_1} \lor m_c)$ to $\KB$.
    \end{itemize}
    In each case, $l_{j,i_j}$ denotes $x_1$ if the literal $l_j$ is the
    positive literal $x$, and $x_2$ if $l_j$ is the negative literal $\neg x$,
    for the variable $x$ of $l_j$. All clauses in $\KB$ are positive and binary.
    For the degree bound, note that $x_1$ appears once in $(x_1 \lor x_2)$ and
    once for each positive occurrence of $x$ in $F$; since $x$ has degree at
    most~3 and appears at least once in each polarity, $x_1$ appears at most~3
    times in $\KB$, and symmetrically for $x_2$. Each $m_c$ appears in at most
    three clauses, one per literal in $c$. Hence every variable has degree at
    most~3.

    For correctness, suppose $F$ has a satisfying assignment $\sigma$. Define
    an explanation $E$ by setting $\neg x_1 \in E$ if $\sigma(x) = 1$, and
    $\neg x_2 \in E$ if $\sigma(x) = 0$, for each variable $x$. Since exactly
    one of $x_1, x_2$ is set to false, the clause $(x_1 \lor x_2)$ is
    satisfied. For each clause $c$, since $\sigma$ satisfies $c$, some literal
    $l_j$ in $c$ is true under $\sigma$, so the corresponding variable
    $l_{j,i_j}$ is false in $E$; the clause $(l_{j,i_j} \lor m_c)$ then
    forces $m_c = 1$, and every manifestation is entailed.

    Conversely, suppose $(\KB, H, M)$ has a valid explanation $E$. For each
    variable $x$, define $\sigma(x) = 1$ if $\neg x_1 \in E$, and $\sigma(x) = 0$
    if $\neg x_2 \in E$. The clause $(x_1 \lor x_2)$ ensures that $x_1$ and
    $x_2$ are not both false, so $\sigma$ is well-defined and consistent. For
    each clause $c$, since $m_c$ must be entailed, some clause $(l_{j,i_j}
    \lor m_c)$ in $\KB$ forces $l_{j,i_j} = 0$, meaning $\sigma$ sets the
    corresponding literal $l_j$ to true, so $c$ is satisfied. Hence $\sigma$
    satisfies $F$.
\end{proof}

The situation changes for positive 3-CNF where the problem is NP-complete already at degree 2. For arbitrary CNF the problem still stays inside NP, i.e., the complexity drops from $\Sigma^P_2$-complete to NP-complete.

\begin{lemma}\label{lemma:degree2cnfplus}
    $\degABD{2}(3\h\mathrm{CNF}^+)$ is $\NP$-hard, and $\degABD{2}(\mathrm{CNF})$
    is in $\NP$. 
\end{lemma}

\begin{proof}
    Membership in $\NP$ for $\degABD{2}(\mathrm{CNF})$ is trivial due to the fact that underlying SAT problem for this language is know to be in $P$. For hardness, we again reduce from $3$-SAT with
    maximum degree~$3$. Without loss of generality, every
    variable appears at least once positively and once negatively. Given a
    $3$-SAT instance $F$, we construct an instance $(\KB, H, M)$ of
    $\degABD{2}(3\h\mathrm{CNF}^+)$ as follows. For each variable $x$ in $F$,
    let $p$ and $n$ denote its number of positive and negative occurrences
    respectively. Introduce fresh hypothesis variables $x_1, \ldots, x_p$
    representing the positive occurrences, $x_1', \ldots, x_n'$ representing
    the negative occurrences, and a fresh manifestation variable $m_x \in M$.
    Add the clauses $(x_1 \lor \cdots \lor x_p \lor m_x)$ and
    $(x_1' \lor \cdots \lor x_n' \lor m_x)$ to $\KB$. For each clause
    $c_k \in F$, create a corresponding clause $r_k$ in $\KB$ by replacing
    each positive (resp.\ negative) occurrence of a variable $x$ by its
    corresponding representative $x_j$ (resp.\ $x_j'$). Set $H = V \setminus M$.
    Since $p, n \geq 1$ and $p + n \leq 3$, every clause in $\KB$ has arity
    at most~$3$ and all literals are positive. Each representative $x_j$
    (resp.\ $x_j'$) appears in exactly two clauses: the clause
    $(x_1 \lor \cdots \lor x_p \lor m_x)$ (resp.\ $(x_1' \lor \cdots \lor
    x_n' \lor m_x)$) and the clause $r_k$ corresponding to its occurrence
    in $F$. Each $m_x$ appears in exactly two clauses. Hence every variable
    has degree at most~$2$.

    For correctness, suppose $F$ has a satisfying assignment $\sigma$. Construct
    an explanation $E$ as follows: if $\sigma(x) = 1$, include $\neg x_1',
    \ldots, \neg x_n'$ in $E$; if $\sigma(x) = 0$, include $\neg x_1, \ldots,
    \neg x_p$ in $E$. For each $x$, the chosen representatives are all
    set to~$0$, so the corresponding clause forces $m_x = 1$, entailing every
    manifestation. The remaining representatives are not in $E$ and may be
    set to~$1$: for each clause $r_k$, since $\sigma$ satisfies $c_k$, at
    least one literal $l_j$ is true under $\sigma$, so its representative is
    not forced to~$0$ by $E$ and can be set to~$1$ to satisfy $r_k$.

    Conversely, suppose $(\KB, H, M)$ has a valid explanation $E$. For each
    $x$, since $m_x$ must be entailed and appears only in the two clauses
    $(x_1 \lor \cdots \lor x_p \lor m_x)$ and $(x_1' \lor \cdots \lor x_n'
    \lor m_x)$, at least one set of representatives must be entirely forced
    to~$0$ by $E$. Define $\sigma(x) = 1$ if all $x_j'$ are forced to~$0$,
    and $\sigma(x) = 0$ otherwise (in which case all $x_j$ are forced
    to~$0$). For each clause $c_k \in F$, the corresponding clause $r_k$
    in $\KB$ must be satisfiable under $\KB \wedge E$, so at least one
    representative in $r_k$ is not forced to~$0$ by $E$. If that
    representative is some $x_j$ (a positive occurrence of $x$), then not
    all $x_j$ are forced to~$0$, so all $x_j'$ must be, giving $\sigma(x)
    = 1$ and satisfying the positive literal $x$ in $c_k$. Symmetrically,
    if the free representative is some $x_j'$, then $\sigma(x) = 0$ and the
    negative literal $\neg x$ in $c_k$ is satisfied. Hence $\sigma$ satisfies
    $F$.

For membership in NP we rely on the fact that
    satisfiability of a CNF formula in which every variable occurs in at most
    two clauses is decidable in polynomial time.
    Given this, a
    nondeterministic algorithm guesses a consistent $E \subseteq \Lits{H}$
    with $|E| \le |H|$ and unit-propagates it into $\KB$. Since propagation only
    deletes or shortens clauses, the occurrence bound is preserved. The algorithm then verifies that $E$ is an explanation (in polynomial time) by checking that $\KB \wedge E$ is satisfiable and that,
    for each $m \in M$, the formula $\KB \wedge E \wedge \neg m$ is
    unsatisfiable. 
\end{proof}

For degree 3 and arbitrary 3-CNF the complexity does however not drop from $\Sigma^P_2$-complete.

\begin{lemma}\label{lemma:deg33cnf}
 $\degABD{3}(3\h\mathrm{CNF})$ is $\Sigma^P_2$-complete.
\end{lemma}

\begin{proof}
For the second claim we for hardness reduce from $\MABD(3\h\mathrm{CNF})$
    with unrestricted degree, which is $\Sigma^P_2$-hard by
    Theorem~\ref{thm:dichotomy}. Given an arbitrary instance
    $(\KB, H, M)$ of this problem, we bound the degree to~$3$ as follows.
    For each variable $x$ that appears more than three times in $\KB$, replace
    the $i$th occurrence of $x$ by a fresh variable $x_i$, and add to $\KB$
    the $2$-CNF clauses forming the implication cycle
    $x_1 \rightarrow x_2 \rightarrow \cdots \rightarrow x_t \rightarrow x_1$,
    where $t$ is the number of occurrences of $x$. Each implication
    $x_i \rightarrow x_{i+1}$ is encoded as the clause $(\neg x_i \lor x_{i+1})$.
    Each variable $x_i$ then appears exactly three times: once as a replacement
    for $x$ in a clause of $\KB$, once as the antecedent in
    $(\neg x_i \lor x_{i+1})$, and once as the consequent in
    $(\neg x_{i-1} \lor x_i)$. The cycle of implications forces all $x_i$ to
    take the same truth value, so they faithfully simulate $x$ throughout $\KB$.
    If $x \in H$ (resp.\ $x \in M$), replace it by $x_1$ in $H$ (resp.\ $M$)
    and treat the remaining $x_i$ as auxiliary hypothesis variables. This
    completes the reduction.
\end{proof}

We continue with NAE where we obtain an analogous result to Lemma~\ref{lemma:degree2cnfplus}. However, the result is not trivial, and both the construction and the analysis differ to the CNF case.

\begin{lemma}\label{lemma:degree2nae3}
    $\degABD{2}(3\h\mathrm{NAE}^+)$ is $\NP$-hard and $\degABD{2}(\mathrm{NAE})$ is in NP.
\end{lemma}

\begin{proof}
The membership argument is similar to that of
    Lemma~\ref{lemma:degree2cnfplus}: we guess a consistent $E \subseteq
    \Lits{H}$ with $|E| \le |H|$ and check in polynomial time that
    $\KB \wedge E$ is satisfiable and that $\KB \wedge E \wedge \neg m$ is
    unsatisfiable for each $m \in M$. The only  difference lies in the
    satisfiability test. 
     Consider a constraint $\mathrm{NAE}(\ell_1, \ldots, \ell_k)$ and suppose
    $E$ assigns one of its literals, say $\ell_i$, $1 \leq i \leq k$. If $\ell_i$ is set to~$1$,
    the constraint is satisfied precisely when the literals are not all
    equal to~$1$, that is, when at least one of the others is~$0$, so it is
    equivalent to the clause $\bigvee_{j \neq i} \neg\ell_j$. Similarly, if $\ell_i$ is
    set to~$0$, it is satisfied precisely when the literals are not all equal
    to~$0$, so it is equivalent to the clause $\bigvee_{j \neq i} \ell_j$. In
    either case the constraint collapses to a single clause, whereas a
    constraint none of whose literals is assigned by $E$ remains in
    $\mathrm{NAE}$ form.
 We thus obtain an instance containing both $\mathrm{NAE}$ constraints and $\mathrm{CNF}$ constraints, but where every variable has maximum degree 2. It is easy to verify that any such instance can be decided in polynomial time.

Assume a literal $l$ appears in two $\mathrm{NAE}$ clauses (potentially with different polarities) \[\mathrm{NAE}(l, x_1, \ldots, x_p) \land \mathrm{NAE}(l, y_1, \ldots, y_q)\] (resp. $\mathrm{NAE}(\neg l, y_1, \ldots, y_q)$). Then these two constraints can only be false if one of them forces $l$ to 1 while the other forces $l$ to 0. Thus, our clauses are logically equivalent to \[\mathrm{NAE}(x_1, \ldots, x_p, \neg y_1, \ldots, \neg y_q)\] (resp $\mathrm{NAE}(x_1, \ldots, x_p , y_1, \ldots, y_q)$).
    Similarly, if a literal appears in $\mathrm{CNF}$ and $\mathrm{NAE}$ clauses $(l \lor x_1 \lor \ldots \lor x_p) \land \mathrm{NAE}(l, y_1, \ldots, y_q)$ (resp. $\mathrm{NAE}(\neg l, y_1 \ldots y_q)$). We end up with one $\mathrm{CNF}$ clause $(x_1 \lor \ldots \lor x_p \lor \neg y_1 \ldots \lor \neg y_q)$ (resp. $(x_1 \lor \ldots \lor x_p \lor y_1 \ldots \lor y_q)$).
    By repeating the above reductions for all variables, we end up with a pure $\mathrm{CNF}$ formula in degree 2, which is solvable in polynomial time.
    Thus $\degABD{2}(\mathrm{NAE}) \in
    \NP$.

    For hardness, we similar to Lemma~\ref{lemma:degree2cnfplus} reduce from $3$-SAT with maximum degree~$3$. Without loss of generality,
    every variable appears at least once positively and once negatively, and unit
    clauses have been eliminated by unit propagation. Given a $3$-SAT instance $F$,
    we construct $(\KB, H, M)$ as follows. For each variable $x_i \in F$ we introduce
    $px1_i, px2_i, nx1_i, nx2_i \in H$ and $mx_i \in M$, and add the constraints
    $\mathrm{NAE}(px1_i, px2_i, mx_i)$ and $\mathrm{NAE}(nx1_i, nx2_i, mx_i)$ to
    $\KB$. The variables $px1_i, px2_i$ represent positive occurrences of $x_i$ and
    $nx1_i, nx2_i$ represent negative occurrences. For each clause $C \in F$:
    \begin{itemize}
        \item If $C = (l_1 \lor l_2 \lor l_3)$, add $\mathrm{NAE}(lx_1, lx_2, lx_3)$
              to $\KB$, where $lx_j$ is $px1_{i_j}$ or $px2_{i_j}$ (resp.\
              $nx1_{i_j}$ or $nx2_{i_j}$) if $l_j$ is the positive (resp.\ negative)
              literal of $x_{i_j}$, chosen to maintain degree~$2$.
        \item If $C = (l_1 \lor l_2)$, introduce fresh $c_x, c_{x2} \in H$ and
              $cm_x \in M$, and add $\mathrm{NAE}(lx_1, lx_2, c_x)$ and
              $\mathrm{NAE}(c_x, c_{x2}, cm_x)$ to $\KB$. Since $cm_x \in M$ must
              be entailed, both $c_x$ and $c_{x2}$ are forced to~$0$, converting
              $\mathrm{NAE}(lx_1, lx_2, 0)$ into the clause $(lx_1 \lor lx_2)$,
              which simulates $C$.
    \end{itemize}
    This completes the reduction. Every variable has degree at most $2$ by construction.

As for correctness, notice that the constraints of the type
$\mathrm{NAE}(lx_1, lx_2, lx_3)$ and
$\mathrm{NAE}(lx_1, lx_2, c_x) \land \mathrm{NAE}(c_x, c_{x2}, cm_x)$
simulate $3$-CNF and $2$-CNF clauses respectively, with the added restriction
that $\mathrm{NAE}(lx_1, lx_2, lx_3)$ does not allow all three literals to be
true simultaneously. Each appearance of a variable $x_i \in F$ is simulated by
one of its dedicated $px$ or $nx$ variables. Note that $px1_i = px2_i = 0$ and
$nx1_i = nx2_i = 0$ cannot both hold simultaneously, since one of these must be
chosen to force $mx_i \in M$ to be true via
$\mathrm{NAE}(px1_i, px2_i, mx_i) \land \mathrm{NAE}(nx1_i, nx2_i, mx_i)$.

    More formally, suppose $F$ has a satisfying assignment $\sigma$. For each $x_i$,
    if $\sigma(x_i) = 1$ set $px1_i = px2_i = 1$ and $nx1_i = nx2_i = 0$; if
    $\sigma(x_i) = 0$ set $px1_i = px2_i = 0$ and $nx1_i = nx2_i = 1$. The explanation
    $E$ consists of the negations of all variables set to~$0$. Each $mx_i$ is entailed
    since one of $\mathrm{NAE}(px1_i, px2_i, mx_i)$ or $\mathrm{NAE}(nx1_i, nx2_i,
    mx_i)$ has its first two variables set to~$0$, forcing $mx_i = 1$. The $px$ and
    $nx$ variables for the same $x_i$ cannot both be set to~$0$ simultaneously,
    ensuring consistency. For each clause $C$, since $\sigma$ satisfies $C$, at least
    one literal is true; if all literals in a $\mathrm{NAE}(lx_1, lx_2, lx_3)$
    constraint happen to be true, we may locally set one to~$0$ without affecting
    other constraints, since each $lx$ variable is dedicated to a single clause
    occurrence. The arity-$2$ case is handled analogously.

    Conversely, suppose $(\KB, H, M)$ has a valid explanation $E$. For each $x_i$,
    define $\sigma(x_i) = 1$ if $nx1_i = nx2_i = 0$ in $E$, and $\sigma(x_i) = 0$
    if $px1_i = px2_i = 0$ in $E$. The constraints $\mathrm{NAE}(px1_i, px2_i,
    mx_i)$ and $\mathrm{NAE}(nx1_i, nx2_i, mx_i)$ ensure that the $px_i$ and $nx_i$
    variables for the same $x_i$ cannot both be simultaneously set to~$0$, so
    $\sigma$ is well-defined. For each clause $C$, the corresponding $\mathrm{NAE}$
    constraint forces at least one $lx$ variable to be false, which by construction
    means the corresponding literal in $F$ is satisfied by $\sigma$. Hence $\sigma$
    satisfies $F$.
\end{proof}

\begin{lemma}\label{lemma:deg33nae}
    $\degABD{3}(3\h\mathrm{NAE}^+)$ is $\Sigma^P_2$-complete.
\end{lemma}
\begin{proof}
    Membership is trivial. For hardness, we reduce from $\MABD(3\h\mathrm{NAE}^+)$
    with unrestricted degree, which is $\Sigma^P_2$-hard by
    Theorem~\ref{thm:dichotomy}. Given an arbitrary instance
    $(\KB, H, M)$, we similarly to Lemma~\ref{lemma:deg33cnf} bound the degree to~$3$ by a suitable implication cycle, and we only show this construction since the rest of the argument is analogous. 
    It thus suffices to simulate each implication $x_i \rightarrow x_j$ using
    $3\h\mathrm{NAE}^+$ constraints. We add the following constraints to $\KB$:
    \begin{itemize}
        \item $\mathrm{NAE}(x_i, x_m, mc_1)$,
        \item $\mathrm{NAE}(x_m, x_j, nc_1)$,
        \item $\mathrm{NAE}(nc_1, nc_2, mc_2)$,
    \end{itemize}
    where $mc_1, mc_2 \in M$ and $x_m, nc_1, nc_2 \in H$ are fresh auxiliary
    variables. This simulates $x_i \rightarrow x_j$ by splitting it into
    $x_i \rightarrow \neg x_m$ and $\neg x_m \rightarrow x_j$. The constraint
    $\mathrm{NAE}(x_i, x_m, mc_1)$ simulates $\mathrm{NAE}(x_i, x_m, 1)$:
    since $mc_1 \in M$ must be entailed to~$1$, the remaining two variables
    cannot both be~$1$, giving $x_i \rightarrow \neg x_m$. The constraint
    $\mathrm{NAE}(x_m, x_j, nc_1)$ simulates $\mathrm{NAE}(x_m, x_j, 0)$:
    since $nc_1$ is forced to~$0$ by the third constraint
    $\mathrm{NAE}(nc_1, nc_2, mc_2)$ (as $mc_2 \in M$ must be entailed,
    forcing $nc_1 = nc_2 = 0$), the remaining two variables cannot both
be~$0$, giving $\neg x_m \rightarrow x_j$.
\end{proof}

We are now ready to prove the main result of this section.

\begin{theorem}\label{thm:abduction-complexity}
    The following hold:
    \begin{enumerate}
        \item \textbf{Degree~$2$.}
        \begin{enumerate}[label=(\alph*)]
            \item $\degABD{2}(2\h\mathrm{CNF}) \in \mathrm{P}$.
            \item $\degABD{2}(3\h\mathrm{CNF}^+)$, $\degABD{2}(3\h\mathrm{NAE}^+)$, and $\degABD{2}(\mathrm{Horn})$  are NP-complete.
        \end{enumerate}
        \item \textbf{Degree~$3$.}
        \begin{enumerate}[label=(\alph*)]
            \item $\degABD{3}(2\h\mathrm{CNF}^+)$ is NP-complete.
            \item $\degABD{3}(3\h\mathrm{CNF})$ and $\degABD{3}(3\h\mathrm{NAE}^+)$ are
                  $\Sigma^P_2$-complete.
        \end{enumerate}
    \end{enumerate}
\end{theorem}

\begin{proof}
    Item~1(a) is Lemma~\ref{lem:IS211deg2inP}. For item~1(b),
    NP-completeness of $\degABD{2}(3\h\mathrm{CNF}^+)$ is
    Lemma~\ref{lemma:degree2cnfplus}, and NP-completeness of
    $\degABD{2}(3\h\mathrm{NAE}^+)$ is Lemma~\ref{lemma:degree2nae3}.
    For $\degABD{2}(\mathrm{Horn})$, membership in $\NP$ is trivial.
    For hardness, we give a polynomial-time many-one reduction from
    $\degABD{2}(3\h\mathrm{CNF}^+)$.
    Given an arbitrary instance $(\KB, H, M)$ of $\degABD{2}(3\h\mathrm{CNF}^+)$,
    construct an instance $(\KB', H, M)$ of $\degABD{2}(\mathrm{Horn})$ as
    follows. For each variable $x \notin M$, replace every positive occurrence
    of $x$ in $\KB$ by $\neg x$ and every negative occurrence by $x$. Then
    delete any clause containing more than one variable from $M$, as such
    clauses are always satisfied and cannot contribute to entailing any
    manifestation. The resulting formula $\KB'$ is Horn: since all variables
    outside $M$ have been negated, every clause contains at most one positive
    literal, namely the variable from $M$ if present. The degree bound is
    preserved since the transformation is a renaming. 
    Correctness is immediate.
    This completes item~1(b).
    Last, item~2(a) is Lemma~\ref{lemma:degree2cnfplus},  and item~2(b) follows from
    Lemma~\ref{lemma:deg33cnf} and Lemma~\ref{lemma:deg33nae}.
\end{proof}

\section{An Improved Algorithm for Degree-bounded Abduction} 
\label{sec:faster}

In this section we construct an improved algorithm for $\degABD{D}(\CNF)$ for any fixed $D \geq 0$. Our aim is thus to prove the following theorem.

\begin{theorem}\label{thm:hybridAlg}
    For any fixed $D \in \mathbb{N}^+$, there is some $c_D <2$ such that $\degABD{D}(\CNF)$ is solvable in time $(c_D)^n$. 
\end{theorem}

To obtain these upper bounds, the idea is to define two algorithms, $A$ and $B$, with different running time behavior:  algorithm $A$ will perform best for small $|H|$, while algorithm $B$ will perform best for large $|H|$ (close to $n$). The upper bound is then obtained by running both algorithms in parallel until one of them finishes. The complexity is thus the minimum obtained by the two algorithms. This leads to a \emph{worst case} ratio between $|H|$ and $n$ where the two running times meet. We begin by defining algorithm A, proving its correctness and establishing its running time. Then we proceed with algorithm B, and finally prove Theorem~\ref{thm:hybridAlg}. For this part we assume that $H \cap M = \emptyset$. This is w.l.o.g since we can simply remove $H \cap  M$ from both $H$ and $M$ and set them to true in $\KB$.

\paragraph{Algorithm A (brute force over $H$).}
Given an instance $(\KB, H, M)$ of $\degABD{D}(\CNF)$, loop through the $2^{|H|}$
full candidate explanations. For each candidate $E \subseteq \Lits{H}$ with
$|E| = |H|$, test satisfiability ($\KB \land E$ satisfiable?) and entailment
($\KB \land E \land \neg M$ unsatisfiable?) over the remaining $n - |H|$
variables. Accept iff
some $E$ passes both tests.

\begin{lemma}
    Algorithm A decides $\degABD{D}(\CNF)$ and can be implemented to run in time \[O^*(2^{|H|}.\gamma_D^{n-|H|}),\] where $\gamma_D = \min(1.1199^{\,D-2},\, 2-\tfrac{1}{2\lfloor{D/2}\rfloor+1}\bigr)$.
\end{lemma}

\begin{proof}
Observe that it is sufficient to restrict attention to full explanations: any non-full explanation $E$ can be extended to a full explanation by filling up with literals according to a satisfying assignment of $\KB \land E$. With this observed, correctness follows easily from the definition. As for the running time, the factor $2^{|H|}$ stems from looping through all full candidates, and the factor $\gamma_D^{n-|H|}$ stems from a degree-bounded sat solver in $n-|H|$ variables.
Note that for entailment where $|M|$ is arbitrary, we can simply fix each $m_i\in M$ one at a time: set $m_i = 0$ and check if $\KB \land E \land \neg m_i$ is unsatisfiable. This gives a linear number of satisfiability and unsatisfiability checks in a formula with $n-|H|$ variables of degree $D$ for each candidate explanation. For $D \leq 8$ we use the sat solver from \cite{jain2024improvedalgorithmsparseinstances} where $\gamma_D = 1.1199^{\,D-2}$. For $D > 8$ we use the solver from \cite{johannsen2009solving} where
$\gamma_D = 2-\tfrac{1}{2\lfloor{D/2}\rfloor+1}$.

For the $ 2-\tfrac{1}{2\lfloor{D/2}\rfloor+1}$ expression, $D/2$ is the maximum value of $\min(q,p)$ where $q,p$ are respectively the number of negative and positive appearances of any given variable.
\end{proof}

We now turn to algorithm $B$. It generates explanation candidates in a different way, namely by \emph{consequence finding} via resolution (cf. e.g. Marquis \citeyear{Marquis2000}). 
The general idea is to observe that via contraposition, $\KB \land E \models M$ holds iff $\KB \land \neg M \models \neg E$ holds. It is thus sufficient to systematically generate \emph{all consequences} of $\KB \land \neg M$, in clausal form. A consequence $C$ obtained this way, if over variables from $H$ exclusively, gives an explanation candidate $E := \neg C$: by construction it is guaranteed that $\KB \land E \models M$. Therefore, such a candidate $E$ needs only to be checked for consistency with $\KB$, that is, check whether $\KB \land E$ is satisfiable.
Consequences of $\KB \land \neg M$ can be found via resolution.
In order to generate only consequences over variables from $H$, algorithm B eliminates all variables from $V \setminus H$ via DP elimination \cite{davis1960computing}. Furthermore, it avoids actually performing resolution, in order to avoid using exponential space. It considers a superset of the consequences we are interested in, but due to the degree-bound it will still be possible to bound them in number in order to deliver the desired running time.

\paragraph{Algorithm B (resolution-based generation).}
Let $(\KB, H, M)$ be an instance of $\degABD{D}(\CNF)$, and set
$F := \KB \cup \{\neg M\}$. Call $A \in \KB$ \emph{active} if
$\var(A) \cap (V \setminus H) \neq \emptyset$, write $Act$ for the set of active
clauses, and for a set $S$ of clauses let $\langle S\rangle_H$ denote the
$H$-literals occurring in $\bigcup S$. Let $\Gamma(F)$ be the \emph{clash graph},
whose vertices are the clauses of $F$, with an edge between two clauses whenever
they share an inner variable in opposite polarities. The algorithm forms a
candidate $E = \neg C_i$ from each clause $C_i$ that is
\emph{(i)} the empty clause,
\emph{(ii)} a clause of $\KB$ with $\var(C_i) \subseteq H$, or
\emph{(iii)} of the form $\langle S\rangle_H$ for some $S \subseteq Act$ such
that $S \cup \{\neg M\}$ induces a \emph{connected} subgraph of $\Gamma(F)$.
Each candidate is tested for satisfiability and entailment exactly as in
Algorithm~A. Accept iff some $E$ passes both tests.

\begin{example}\label{ex:deg4-res}

We retake the instance from example~\ref{ex:deg4}.
All six clauses are \emph{active}, since every clause contains variables from $V \setminus H = \{x,y\}$. With $\neg M=(\neg x)$, eliminating $V \setminus H = \{x,y\}$ from $F=\KB\cup\{\neg M\}$ leaves two clauses over $H$, we denote them $C_A, C_B$. The clause $C_A$ is produced by the two-step resolution
{\small
\[
(\neg x) \bowtievar{x} (\neg a\vee x\vee y)=(\neg a\vee y), \;
(\neg a\vee y) \bowtievar{y} (\neg y\vee b)=(\neg a\vee b).
\]
}

\noindent
Its leaf set $S=\{C_1,C_2\}$ is such that $S\cup\{\neg M\}$ is clash\nobreakdash-connected in $\Gamma(F)$ -- $C_1$ clashes with $\neg M$ on $x$ and with $C_2$ on $y$ -- and it decodes to $C_A = \langle S\rangle_H=(\neg a\vee b)$. The clause $C_B$ is the one\nobreakdash-step resolvent $(\neg x)\bowtievar{x}(\neg c\vee x)=(\neg c)$. The produced explanation candidates are hence $E_A := \neg C_A = \{a, \neg b\}$, and $E_B := \neg C_B = \{c\}$.
Both candidates are valid explanations, one verifies that both $\KB \land E_A$ and $\KB \land E_B$ are satisfiable, and that $\KB \land E_A \models x$ and $\KB \land E_B \models x$.
Note that these are not full explanations (but can be extended to full ones). The brute force algorithm would enumerate full explanation candidates, and thus find only full explanations. 
\end{example}

\begin{lemma} \label{lemma:b_correct}
    Algorithm $B$ decides $\degABD{D}(\CNF)$.
\end{lemma}

\begin{proof}
    The soundess of the algorithm is immediate, since every candidate is  checked for satisfiability and entailment. We turn to completeness.
    Take an arbitrary $\MABD(\CNF)$ instance $(\KB, H, M)$. Let $E$ be a valid explanation. We have that $\KB \land E \models M$ iff $\KB \land E \land \neg M \models \bot $ iff $ \exists (V \setminus H) \KB \land \neg M \land E \models \bot$. Thus all explanation candidates $E$ are assignments to $H$ variables that make $\exists (V \setminus H) \KB \land \neg M$ unsatisfiable. It suffices thus to apply DP elimination \cite{davis1960computing} on the $V \setminus H$ variables from $\KB \land \neg M$ (i.e. eliminate all $V \setminus H$ variables, one at a time, via resolution). The resulting formula is in $\CNF$ over $H$ variables only, and the negation of each of its clauses gives all candidates $E$ that (together with $\KB$) entail $M$. Note that this includes \emph{old} (unchanged) clauses from $\KB$, as well as \emph{new} clauses derived via DP elimination.
    Hence, it suffices to show that all such candidates are included in those tested by the algorithm.

It is obvious from the definition of the algorithm that the empty set candidate and \emph{old} clauses from $\KB$ are tested (conditions 1 and 2). Let now $E$ be a \emph{new} candidate and be $C := \neg E$ the clause behind it, that is, $C$ is derived by the DP elimination mentioned above. Denote by $S$ the leaf set of the derivation tree of $C$. We remind that the derivation tree is constructed as follows: $C$ is the root, the left and right branches are its ``parent'' clauses whose resolution produces $C$, expand every clause into its ``parents'' until we reach the original clauses. One observes that $S \subseteq Act \cup \{\neg M\}$. Any literals in $\langle S\rangle_H$ are not resolved, and thus must also appear in $C$. Any $V\setminus H$ variables disappear. The clause $\neg M$ has no $H$ variables that can appear in $C$. Last, any subset of the clauses of $F$ that does not form a connected subgraph of $\Gamma(F)$ cannot be the leaf set of any derivation tree, since two clauses can only resolve on some variable if it appears with different polarities in each of them, and since any intermediate clauses inherit the literals from the original clauses. We conclude that $E = \neg C$ is tested by the algorithm, due to condition 3.
Note that algorithm B considers in condition 3 more candidates than pure consequence finding would deliver, therefore it is crucial to also test explicitly for entailment.
\end{proof}

We proceed by analyzing the complexity. Here, as expected, the degree bound is important.

\begin{lemma} \label{lemma:bounded}
    Let $F = \KB \land \neg M$ where each variable in $F$ has degree at most $D$. Algorithm $B$ processes at most $O^*(2^{(D-1)(n-|H|)})$ clauses.
\end{lemma}

\begin{proof}
    Let $m := n-|H|$ and let $F_m \subseteq F$ be the set of clauses of $F$ that contain at least one of the eliminated variables (this implies that $F_m \subseteq Act \cup \{\neg M\}$).
    If $F_m$ does not form a connected clash graph as defined in Algorithm B, and forms instead two or more disconnected components of clauses, then any derivable clause can only use clauses from a single component in its derivation tree. Thus the number of clauses is an addition of the clauses derived from each component. The worst case is thus when the original clauses are all connected. We establish an upper bound on $|F_m|$ in this case. The graph of clauses is connected only if the incidence graph of $F_m$ is also connected (the bi-partite graph with clauses and variables from the eliminated set as vertices). Let $|Edges|$ be the number of edges of the incidence graph. Since each variable appears in at most $D$ clauses, $|Edges| \leq \sum_{i=1}^{m}D \leq m\cdot D$. A connected graph with $m+|F_m|$ vertices has at least $|Edges| \geq m+|F_m| -1$ edges. Combining both inequalities gives us $m + |F_m| -1 \leq m\cdot D$ and hence $|F_m| \leq m(D-1) +1$. Thus the number of new clauses considered due to condition 3 of algorithm B is at most $O^*(2\cdot 2^{(D-1)m}) = O^*(2^{(D-1)m})$.
\end{proof}

\begin{lemma}
    Let $D$ be the maximum degree of $\KB$. Algorithm $B$ has a time complexity of \[O^*(2^{(D-1)(n-|H|)} \cdot \gamma_D^{n})\] when $|M|$ = 1 and \[O^*(2^{D(n-|H|)} \cdot \gamma_D^{n})\] when $|M|$ is arbitrary, where  $\gamma_D = \min(1.1199^{\,D-2},\, 2-\tfrac{1}{2\lfloor{D/2}\rfloor+1}\bigr)$.
\end{lemma}

\begin{proof}
    The algorithm checks the number of clauses, which by Lemma~\ref{lemma:bounded} is bounded by $O^*(2^{(T-1)(n-|H|)})$ where $T$ is the degree of $F = \KB \land \neg M$. When $|M|$ = 1, $\neg M$ simply fixes the variable $M$ to 0, and does not increase $D$, and thus $T = D$. In the case of arbitrary $|M|$, the degree of the variables in $M$ is $T = D + 1$, and thus the degree of $F$ is $D+1$. We simply check all candidate clauses as described in algorithm $B$, each clause has a linear number of SAT/UNSAT checks in the remaining variables of $\KB$, hence we get the same $\gamma_D$ as in algorithm $A$. Since the tested assignments are not guaranteed to be full in $H$, the exponent for $\gamma_D^{n}$ is $n$ and not $n-|H|$ in the worst case. 
\end{proof}

We note that since algorithm $B$ does not materialize the DP resolution procedure, it only takes polynomial space. It pays for this by considering more candidates and therefore it needs to check for entailment, too. However, this only adds a linear factor.
We now prove theorem~\ref{thm:hybridAlg}.

\begin{proof}{(Theorem~\ref{thm:hybridAlg})}
    We run both algorithms $A$ and $B$ in parallel, and stop when one of them answers. The complexity of this algorithm is thus $\min(O^*(2^{T(n-|H|)}. \gamma_D^{n}),O^*(2^{|H|}.\gamma_D^{n-|H|}) )$, where $T = D$ (resp. $D-1$). The worst case is when the two are equal: $2^{T(n-|H|)}. \gamma_D^{n} = 2^{|H|}.\gamma_D^{n-|H|}$. We take $\log_2$ of both sides, and set $a = \log_2(\gamma_D)$, and $m = n - |H|$. We have $T\cdot m + a\cdot n = n-m + a \cdot m$. After simplification, we have the ratio of non-$H$ variables in the worst case: $\frac{m}{n} = \frac{1-a}{T+1-a}$. 
    Now take the expression of algorithm A at the worst case: $2^{|H|}\cdot\gamma_D^{n-|H|} = (2^{|H|/n}\cdot 2^{(a(n-|H|))/n})^n = (2^{E})^n  =  (c_D)^n$ where $E = (|H| + a\cdot m) /n = 1-(1-a).\frac{1-a}{T +1-a} = 1 - (\frac{(1-a)^2}{T +1 -a})$. We have $a = \log_2(\gamma_D)$ as the base of the SAT solving algorithms for degree bounded $\CNF$, thus $a < 1$, thus we deduce $E < 1$. Thus we have $ c_D < 2$ .
\end{proof}

Note that one can compute concrete values of $c_D$ for specific $D$, by substituting $a = \log_2(\gamma_D)$ and $T = D$ or $T = D - 1$, respectively.
For $D \in \{3,4,5,6,7\}$ one obtains the values displayed in Table~\ref{table1}.

\begin{table}
\[
\small
\begin{array}{l|cccccc}
D & 3 & 4 & 5 & 6 & 7 \\\hline
c_D, |M| = 1 & 1.6856 & 1.8361 & 1.9217 & 1.9692 & 1.9925\\
c_D, |M| > 1 & 1.7625 & 1.8700 & 1.9357 & 1.9740 & 1.9936
\end{array}
\]
\caption{Values of $c_D$ for specific $D$.}
\label{table1}
\end{table}

These values can be (greatly) improved for specific choices of clauses and $D$.

\begin{lemma} \label{lemma:2cnfplus}
    $\degABD{3}(\text{2-CNF$^+$})$ is solvable in time $O^*(1.0887^n)$. 
\end{lemma}

\begin{proof}
    For an instance of $\degABD{3}(\text{2-CNF$^+$})$ we eliminate all $V\setminus( H \cup M)$ by DP elimination (recall the proof of Lemma~\ref{lemma:b_correct}). Since they all appear positively, this will simply mean deleting any clauses that contain one of those variables.
    Now we have a $\KB$ where all variables are either in $M$ or in $H$, and where every variable appears at most 3 times. Now take any $x \in H$, if $x$ does not appear in the same clause as a variable from $M$, it can never contribute to an explanation. Indeed, in CNF$^+$, only negative assignments can imply anything, and they can only imply positive literals, thus there cannot be any entailment except if $x$ shares a clause with $m \in M$. Thus we can simply replace $x$ by $\top$.
    
    Now we have the following: only variables in $M \cup H$, and every variable appears at most 3 times,
    and every $H$ variable appears in some clause with an $M$ variable.
 Thus the clauses containing $M$ contain all the variables, thus every $M$ variable has at most 3 $H$ variables that appear with it.
Different $M$ variables sharing the same $H$ variable only increase the ratio.
  Thus we can conclude that $|M| \geq (1/4) n$.
   
   Now, we reduce our instance into a SAT instance as follows: for every $m \in M$ that appears in up to 3 clauses: $(l_1 \lor m) \land (l_2 \lor m) \land (l_3 \lor m)$, we delete these clauses and replace them by the clause $(\neg l_1 \lor \neg l_2 \lor \neg l_3)$. This concludes the reduction. For correctness we simply observe that $m$ is entailed iff one of those literals is $\bot$.
    Now we have a SAT instance where every variable has degree at most 3, and where the number of variables is at most $(3/4)n$. Thus it can be solved in $O^*(1.1199^{(3/4)n}) = O^*(1.0887^n)$.
\end{proof}

For full 2-CNF we obtain a marginally worse bound.

\begin{lemma} \label{lemma:2cnf}
     $\degABD{3}(\text{2-CNF})$ is solvable in 
\[O^*(\min(2^{|H|}, 4^{n-|H|})) \subseteq O^*(2^{2n/3}) \subseteq O^*(1.5875^n)\] time.
\end{lemma}

\begin{proof}
We can brute force over the full assignments to $H$ in $O^*(2^{|H|})$ time since each test is 2-SAT.
For the second bound, first we do a simple preprocessing and remove every $m$ with $\KB \models m$. This is a 2-SAT test, and any consistent $E$ entails such an $m$.
Then, if $\KB \wedge E$ is consistent and $KB \not\models m$, then $\KB \wedge E \models m$ iff unit propagation from $E$ derives $m$.
This follows from unit propagation, which is complete for 2-CNF. Propagating $E \cup \{\neg m\}$ yields complementary literals $\ell, \neg\ell$. They cannot both come from $E$, since $\KB \wedge E$ is consistent. They cannot both come from $\neg m$, since then $\neg m \leadsto \ell \leadsto m$ and $KB \models m$. So $\neg m \leadsto \ell$ and $E \leadsto \neg \ell$. The contrapositive of the first is $\neg\ell \leadsto m$, hence $E \leadsto m$.
So an explanation exists iff unit propagation derives all of $M$ from some set $W$ of hypothesis literals where $\KB \wedge W$ is consistent. Such a derivation is described by recording, for each non-hypothesis variable $v$, either ``not derived'' or the clause $C$, $v, \neg v \in C$, that derives the literal of $v$ in $C$. Since $C = (\ell \vee q)$ derives $\ell$ from its parent $\neg q$, there are at most $1 + \deg(v) \leq 4$ choices per variable.

The algorithm then guesses one choice for every non-hypothesis variable and in polynomial time checks that (1)
every $m$ is derived positively, (2) every parent is a hypothesis literal or a derived literal, and (3)
that the parent pointers are acyclic.
Let $W$ be the set of hypothesis literals that occur as parents. The algorithm accepts iff $\KB \wedge W$ is satisfiable, which is a 2-SAT test.

For correctness, if the algorithm accepts, $W$ is an explanation: it is consistent, and the derivation shows $\KB \wedge W \models m$ for each $m$. Conversely, given a full explanation $\rho$, run unit propagation from $\rho$ and record the clause that first derives each literal. By the observation above this derives all of $M$. The recorded clauses form one of the guesses, and $W \subseteq \rho$ is consistent.

For the running time, the second algorithm takes $O^*(4^{n-|H|})$. If $|H| \le 2n/3$, brute force runs in $O^*(2^{2n/3})$. Otherwise $4^{n-|H|} < 2^{2n/3}$. 
\end{proof}

For full $\CNF$ with degree 2 the bound is worse, but still an improvement over Theorem~\ref{thm:hybridAlg}.

\begin{lemma}\label{lemma:degree2cnf}
    $\degABD{2}(\CNF)$ is solvable in time $O^*(1.3247^n)$.
\end{lemma}

\begin{proof}
    Assume an arbitrary instance of $\degABD{2}(\CNF)$. First, we  eliminate all $x \in V \setminus(H \cup M)$ in the following sense: for any $x$ that appears with one polarity, we delete all clauses it appears in, and for any $x$ that appears twice with opposite polarities in clauses $(x \lor l_1 \lor \ldots \lor l_p) \land (\neg x \lor l_1' \lor \ldots \lor l_q')$ we delete both clauses and add the clause $(l_1 \lor \ldots \lor l_p \lor l_1' \lor \ldots \lor l_q')$. We notice the formula stays in degree 2 after this. If some $m \in M$ has all appearances in clauses deleted, we answer no, since $m$ now cannot be entailed.

    Now, we have a $\KB$ that only contains variables in $M \cup H$. First we analyze some cases where no branching is required: if some $m \in M$ appears only once in a clause $(l_1 \lor \ldots \lor l_k \lor m)$, it can only be entailed if this clause is false when $m = 0$, thus we must have $\neg l_1 \land \ldots \land \neg l_k$ in an explanation. If $m$ appears twice in two 2-CNF clauses of the type $(l_1 \lor m) \land (l_2 \lor m)$, we delete both clauses and add $(\neg l_1 \lor \neg l_2)$. Notice that this keeps degree 2 of $\KB$. This means we can branch on assignments that entail $M$ and verify satisfiability in polynomial time. 

    Now we assume any $m \in M$ appears in at least two clauses, and that at least one of which has arity more than 2, such as $(l_1 \lor \ldots \lor l_p \lor m) \land (l_1' \lor \ldots l_q' \lor m)$. In this case we branch on either $l_1 = \ldots = l_p = 0$ or on $l_1' = \ldots = l_q' = 0$. The variable $m$ is also set to 1 and both clauses disappear. The worst case for this branching is if each branch sets as few variables as possible, in this case $m$ appears in one 2-CNF clause and in one 3-CNF clause. This corresponds to a $(2,3)$ branching vector yielding a branching factor of $1.3247$ and hence a complexity of $O^*(1.3247^n)$ (we refer to Fomin and Kratsch (\citeyear{FominK10}) for the computation of branching factors).

    To complete the analysis and correctness of the algorithm, we must analyze the cases where there is more than one variable $m \in M$ in the same clause. First, if two or more of the $M$ variables in the clause are positive, then we cannot entail either of them, and the clause is never branched on. If the clause contains one $m \in M$ positive, but also contains some other $m_i \in M$ that is negative in the same clause, we must first entail every such $m_i$. Since they have degree two, they can have at most one more appearance. If they do not appear positively in a clause, they cannot be entailed and the clause is not branched on. If they do appear, if the clause they appear in only has $H$ literals, we must add them to the list of literals to falsify from our original first clause. Else, if there is another $m_j \in M$ in the same clause as $m_i$, we recursively entail $m_j$ without branching. If we hit a dead end (the current $m_j$ has no other appearances and cannot be entailed) or a loop (the current $m_j$ entailment depends on an $M$ variable already in the implication chain, and thus the entailment of $m_j$ is not possible), we return false as an answer, since $m_i$ can not be entailed. In either case, the worst complexity still emerges only when each clause contains at most one $M$ variable.
\end{proof}

\section{Conclusion}
\label{sec:conclusion}

We studied degree-bounded propositional abduction from two angles. At the coarse-grained level, we investigated how restricted knowledge bases and degree bounds affected classical complexity. 
At a fine-grained level we described how the degree bounds affects precise, exponential running times, and obtained (for every fixed degree $D$) an $O^*(c_D^{\,n})$ algorithm with $c_D<2$. We remind that without degree bound, such languages have no algorithm better than brute force under SETH \cite{lagerkvist2025b}. 
We close with some most promising future research directions.

\paragraph{Related parameterizations.}

Our results may be compared with existing FPT algorithms for abduction, based on
backdoors, on the abduction-specific parameters $|H|$ and $|M|$, or on
\emph{tree-width}. Each has drawbacks: backdoors~\cite{backdoorpaper} seem
impractical since abduction has almost no non-trivial tractable classes, $|H|$
and $|M|$ yield FPT only for certain fragments~\cite{MahmoodMS21}, and the
treewidth algorithm~\cite{tw1,tw2}, though unconditional, is
double-exponential in $\mathsf{tw}$ and thus limited to \emph{very} small values.
Our result is largely incomparable and may apply where treewidth fails. A
natural continuation is to combine it with backdoors, allowing a small number of
high-degree variables.

\paragraph{Other forms of abduction.}

There are many variants of abduction in the literature and it seems likely that Theorem~\ref{thm:hybridAlg} can be extended to at least some of them. For example, in \emph{positive} abduction we require that the explanation consists only of positive literals, and Algorithm A can be adapted by replacing its inner routine with the corresponding algorithm of~\cite{lagerkvist2025b}.  The analysis of Algorithm B could then benefit from only investigating candidate clauses whose negations are purely positive assignments.

\paragraph{Post ETH}
    OpenAI and Anthropic have recently published algorithms for solving the $k$-SAT in \emph{subexponential} time $2^{o(n)}$.
    In particular this for every $c > 1$ is faster than $O^*(c^n)$ and refutes the long lived \emph{exponential-time hypothesis}. The published result is still under review by experts, but it has been largely accepted by the complexity theory community. In light of this devolvement, we give a few quick remarks about how this affects our results. Firstly, we use SAT solvers as black boxes in algorithms A and B, which reduces the upper bounds in Table~\ref{table1} (produced by Theorem~\ref{thm:hybridAlg}). For $3 \leq D \leq 7$ and $|M| = 1$ we then get $1.5874, 1.6818, 1.7411, 1.7818, 1.8114$ and for $|M| > 1$ instead $1.6818, 1.7411, 1.7818, 1.8114, 1.8340$. For 2-CNF (considered in Lemma~\ref{lemma:2cnfplus} and Lemma~\ref{lemma:2cnf}) a subexponential algorithm can be obtained by a simple reduction: first, an existential elimination of all variables outside $H \cup M$. This gives us an instance where each $m \in M$ is forced iff another literal containing it is set to false, this gives us one unbounded arity clause for each $M$ variable, thus a linear number of such clauses. These instances of SAT are then solved in subexponential time. Similarly, the $\degABD{2}(\text{CNF})$ problem from Lemma~\ref{lemma:degree2cnf} has a simple reduction: after existential elimination as discussed in the other case, every $M$ variable appears at most twice, and thus can only be forced if all literals of one those two clauses as set to false, this gives an OR of two terms of literals, after distributing the OR we are left with 2-CNF clauses, as well as the linear number of unbounded width clauses from the original problem which did not contain positive $M$ variables. Languages outside $\NP$ are still open. Possible direction for research might include extending the new algorithm to those cases, or give new lower bounds based on new hardness assumptions.

\bibliographystyle{ACM-Reference-Format}
\bibliography{ref}

\end{document}